%% file: rivf_paper.tex
\documentclass[conference,a4paper]{IEEEtran}
\IEEEoverridecommandlockouts

\usepackage{cite}
\usepackage{amsmath,amssymb}
\usepackage{graphicx}
\usepackage{booktabs}
\usepackage{multirow}
\usepackage{array}
\usepackage{url}
\usepackage{balance}
\usepackage{placeins}
\usepackage{float}
\usepackage[colorlinks=true, linkcolor=blue, citecolor=blue, urlcolor=blue]{hyperref}
\graphicspath{{figures/}}
\newcommand{\method}{\textsc{DCVC-RT-VCM}}
\newcommand{\mapmetric}{\mathrm{mAP}@0.5}
\newcommand{\mapfull}{\mathrm{mAP}@[0.5{:}0.95]}

\begin{document}

\title{Task-Oriented Variable-Rate DCVC-RT for Object Detection}

\author{
\IEEEauthorblockN{
\textsuperscript{1}Dang BuiDinh,
\textsuperscript{1}Truong VuXuan,
\textsuperscript{1}Duy PhamThe
\\[0.25em]
\textsuperscript{1}An NguyenThanh,
\textsuperscript{1}Xiem HoangVan, and
\textsuperscript{1}Minh DoNgoc\textsuperscript{*}
},

\IEEEauthorblockA{
\textit{\textsuperscript{1} University of Engineering and Technology, Vietnam National University, Hanoi, Vietnam}\\
$^*$\textit{Corresponding authors  (dongocminh@vnu.edu.vn)}
}}

\maketitle

\input{chapters/0_Abstract}

\input{chapters/1_Introduction}

\input{chapters/2_Related_Work}

\input{chapters/3_Proposed_Method}

\input{chapters/4_Experimental_Setup_and_Results}

\input{chapters/5_Conclusion}

\bibliographystyle{IEEEtran}
\bibliography{references}

\end{document}

%% file: chapters/0_Abstract.tex
\begin{abstract}
Practical neural video codecs primarily optimize reconstruction fidelity, whereas machine-centric analytics require rate-efficient preservation of task-relevant information. This paper adapts DCVC-RT, a practical single-model variable-rate neural video codec, for object detection by reformulating its P-frame optimization under detector-feature supervision. We jointly adapt the inter-frame DMC and a cloned YOLOv5s frontend using a quality-conditioned rate--task objective, while keeping the intra-frame codec and teacher branch frozen; the detector backend is not involved in fine-tuning. The proposed adaptation retains DCVC-RT's recurrent coding structure and module-bank-based rate control, requires no detection annotations during codec fine-tuning, and introduces no additional semantic bitstream. On eight SFU-HW-Objects-v1 Class-C and Class-D sequences, using actual coded-stream rates, DCVC-RT-VCM achieves average HEVC-anchored BD-rates of \textbf{-62.7\%}/\textbf{-64.6\%} for mAP@0.5/mAP@[0.5:0.95], compared with \textbf{-54.9\%}/\textbf{-58.1\%} for pretrained DCVC-RT. At matched bitrates, it also achieves the highest detection accuracy among actual-bitstream methods at four of six evaluated rates, while codec-only throughput remains essentially unchanged. These results demonstrate that task-oriented adaptation can shift a practical variable-rate neural codec toward more favorable rate--detection operating points without altering its inference topology. 
\end{abstract}

%% file: chapters/1_Introduction.tex
\section{Introduction}

Video compression has traditionally been designed around the
reconstruction of signals for human consumption. This assumption is
increasingly mismatched with emerging video-analytics pipelines, where
compressed video is often transmitted to an edge or cloud processor and
consumed primarily by machine-vision algorithms. In such scenarios,
preserving all visually perceptible details is not necessarily
rate-efficient: information that contributes little to the downstream
task may still incur substantial coding cost. Video coding for machines
(VCM) therefore shifts the objective from conventional
rate--distortion optimization toward the preservation of task-relevant
information under a bitrate constraint \cite{vcm,yang2024vcm}.

\input{chapters/figure/fig4_teaser}

A number of learned coding approaches have explored this principle by
optimizing compressed representations for downstream analysis
\cite{hmfvc,deepsvc,svc}. Most closely related, Hadizadeh and Bajic
\cite{svc} proposed a scalable codec whose machine base layer matches
YOLOv5 features without requiring object annotations, but whose
dedicated base/enhancement architecture targets prescribed operating
points rather than the wide-rate, low-latency control sought by
practical neural video codecs.

DCVC-RT~\cite{dcvcrt} was recently designed for practical neural
video compression, reducing operational complexity and introducing
module-bank-based rate control to enable a broad range of operating
qualities within a single model. Its optimization nevertheless remains
reconstruction-oriented, leaving a mismatch between the codec's
rate--distortion criterion and the task-relevant information actually
required by a downstream machine-vision consumer.

This work addresses this mismatch by adapting DCVC-RT to object
detection while retaining its native recurrent coding architecture and
single-model variable-rate mechanism: following the feature-matching
principle of \cite{svc}, a frozen YOLOv5s teacher supervises a cloned
frontend trained jointly with the DCVC-RT P-frame network, while the
rate--task objective is conditioned on a base quality index that
preserves DCVC-RT's inherited frame-dependent module-bank control.
The main contributions of this work are summarized as follows:
\begin{itemize}
    \setlength{\itemsep}{1pt}
    \item We adapt the practical DCVC-RT codec for object detection by
    integrating the feature-matching supervision of \cite{svc} into its
    native recurrent P-frame coding path, without introducing an
    additional semantic bitstream or modifying the codec inference
    topology.

    \item We formulate task-oriented training within DCVC-RT's
    single-model variable-rate framework by separating the base
    quality index from the frame-dependent effective quality indices.
    The base index controls the rate--task trade-off through
    $\lambda(q)$, while the inherited effective indices preserve
    DCVC-RT's original module-bank-based temporal quality control.

    \item We provide an actual-bitstream evaluation on
    SFU-HW-Objects-v1 Class D and Class C against pretrained DCVC-RT,
    HEVC, and an exploratory scalable baseline, characterizing
    rate--detection performance and codec-only throughput; adaptation
    changes the rate--accuracy operating balance while preserving
    DCVC-RT's coding speed.
\end{itemize}

%% file: chapters/figure/fig4_teaser.tex
\begin{figure}[t]
\centering
\includegraphics[width=\columnwidth]{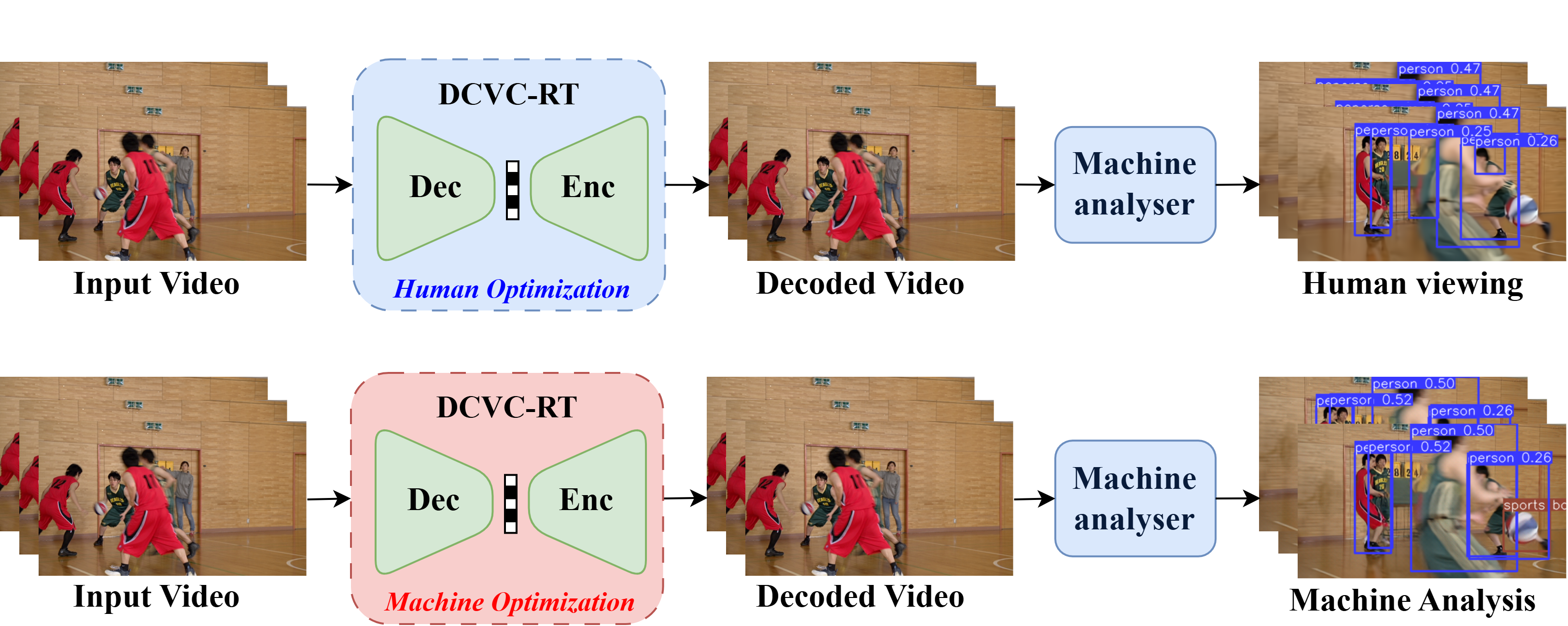}
\caption{Reconstruction-oriented DCVC-RT versus the proposed task-oriented
DCVC-RT-VCM. The same single-model variable-rate coding structure is retained,
while the P-frame path is adapted for object detection.}
\label{fig:teaser}
\end{figure}

%% file: chapters/2_Related_Work.tex
\section{Related Work}
\label{sec:related-work}

\subsection{Learned Video Compression}
\label{sec:learned-vc}

Learned video compression has progressed from explicit predictive
coding \cite{dvc} through conditional inter-frame coding
\cite{ssf,canfvc} to feature-domain contextual conditioning
\cite{dcvc,dcvctcm}. DCVC-RT \cite{dcvcrt} targets practical deployment
through implicit temporal modeling, a compact low-resolution latent
representation, and module-bank-based rate control, enabling a broad
range of operating qualities within one model. We retain this coding
structure and rate-control mechanism while adapting the P-frame
objective toward machine-task relevance.

\subsection{Video Coding for Machines}
\label{sec:vcm-related}

VCM seeks compact visual representations that preserve information
required by downstream analysis rather than reconstructed-signal
fidelity alone \cite{vcm,yang2024vcm}. Existing approaches span direct
feature compression \cite{kim2024msfc,transvfc}, semantic-preserving
video coding \cite{tian2023smc,tian2024lowbitrate}, and scalable
representations supporting both machine and human consumption
\cite{choi2022image,choi2022svc,hmfvc,deepsvc,svc}. These formulations reduce
task-irrelevant information either by transmitting machine features,
introducing semantic representations, or constructing dedicated
human--machine coding layers.

The closest prior work is Hadizadeh and Bajic's scalable codec
\cite{svc}, whose feature-matching base layer enables training without
object annotations -- the principle we adopt, but within DCVC-RT's
recurrent P-frame path rather than a dedicated scalable layer. Ge et
al. \cite{ge2024taskaware} instead adapt encoder-side mode and GOP
control while keeping the decoder frozen; we directly fine-tune the P-frame network under a quality-conditioned rate--task objective, while retaining
DCVC-RT's native coding structure, bitstream syntax, and
single-model variable-rate operation.

%% file: chapters/3_Proposed_Method.tex
\section{Proposed Method}
\label{sec:method}
\subsection{Task-Oriented Adaptation of DCVC-RT}

\input{chapters/figure/fig1_architecture}

Let
$\mathbf{x}=\{x_0,x_1,\ldots,x_6\}$
denote a seven-frame training clip, where $x_0$ is intra-coded
and the remaining six frames are coded predictively.
Fig.~\ref{fig:architecture} summarizes the training architecture.
The pretrained intra-frame model (DMCI) initializes the decoded-picture
buffer and remains frozen throughout fine-tuning, following the recurrent
P-frame coding structure of DCVC-RT \cite{dcvcrt}. DMC is initialized
from the pretrained DCVC-RT model and is the codec component adapted
for object detection; the underlying coding topology is unchanged.

Task supervision follows the feature-matching principle of \cite{svc}.
The original frame $x_t$ is passed through the first five layers
(frontend layers 0--4) of a frozen pretrained YOLOv5s network
\cite{yolov5} to obtain the reference feature
\begin{equation}
    F_t = T(x_t),
    \label{eq:teacher}
\end{equation}
where $T(\cdot)$ denotes the frozen teacher frontend. In parallel, the
decoded frame $\hat{x}_t$ is processed by a cloned frontend,
\begin{equation}
    \hat{F}_t = S(\hat{x}_t),
    \label{eq:student}
\end{equation}
initialized from the same pretrained YOLOv5s model. The cloned frontend
is optimized jointly with DMC, while the teacher frontend remains frozen;
the remaining detector backend is not involved in fine-tuning.

The teacher and cloned frontend are used only to construct the training
objective. During evaluation, decoded frames from all compared methods
are processed by the same pretrained YOLOv5s detector, so differences
in task performance reflect the coded video content rather than changes
to the detector. We refer to the resulting adapted model as \method{}.

This setup requires no detection annotations during codec fine-tuning
and introduces no semantic side information into the transmitted
bitstream. Unlike \cite{svc}, the feature-supervision mechanism is
integrated directly into the recurrent P-frame path of DCVC-RT rather
than implemented through a dedicated scalable base layer.

\subsection{Variable-Rate Task Conditioning}

A key requirement of the adaptation is to retain DCVC-RT's
single-model variable-rate operation, controlled through learned
module banks \cite{dcvcrt} rather than separately trained codec
instances. We therefore distinguish a \emph{base quality index}, which
determines the rate--task operating condition of a training clip, from
the \emph{effective frame quality indices}, which preserve the
hierarchical temporal quality allocation of the pretrained codec. For each training clip, a base quality index is sampled as
\begin{equation}
    q \sim \mathcal{U}\{0,\ldots,63\}.
    \label{eq:qbase}
\end{equation}
Following the hierarchical quality-control strategy of DCVC-RT
\cite{dcvcrt}, the frame-level quality index is then offset according to temporal
position. For the seven-frame Vimeo-90K clips used in this work, the
resulting indices are
\begin{equation}
    q_0=q,
    \qquad
    \mathbf{q}_{\mathrm{eff}}
    =
    [q+8,\;q,\;q+4,\;q,\;q+4,\;q],
    \label{eq:qeff}
\end{equation}
where $q_0$ is the I-frame index and the six entries of
$\mathbf{q}_{\mathrm{eff}}$ are the six P-frame indices, kept within
DCVC-RT's extended module-bank range $q_{\mathrm{eff},t}\in[0,71]$. $q_{\mathrm{eff},t}$ selects the corresponding DCVC-RT module-bank
parameters, controlling the codec's realization at that frame, whereas
the base index $q$ specifies the task--rate trade-off used for
optimization; the loss multiplier $\lambda(q)$ is likewise determined
only by $q$, not by the effective frame index. To map the discrete
base-quality range to a continuous range of rate--task trade-offs, we use exponential interpolation,
\begin{equation}
    \lambda(q)
    =
    \lambda_{\min}
    \left(
    \frac{\lambda_{\max}}{\lambda_{\min}}
    \right)^{q/63},
    \quad
    \lambda_{\min}=1,\quad
    \lambda_{\max}=64.
    \label{eq:lambda}
\end{equation}
Hence, a lower base index emphasizes rate while a higher index
emphasizes task-feature preservation, with the objective held fixed
within a clip while DCVC-RT's inherited offsets continue to
redistribute quality across frames as originally designed. We
deliberately condition $\lambda$ on the base index $q$ rather than
on the effective per-frame index $q_{\mathrm{eff},t}$. Coupling the
two would confound the task--rate trade-off with the hierarchical
offsets in \eqref{eq:qeff}, which are designed purely for temporal bit
allocation and not for rate--task balance: a frame offset to a higher
$q_{\mathrm{eff},t}$ would then implicitly demand higher task
fidelity, even though its purpose is only to allocate more bits for
prediction quality. Conditioning $\lambda$ solely on $q$ keeps the two
mechanisms orthogonal --- $q_{\mathrm{eff},t}$ governs how bits are
distributed across frames, while $q$ governs how strongly
task-feature preservation is weighted against rate for the whole
clip.

\input{chapters/table/table_sequences}
\input{chapters/table/table_matched_rate}
\subsection{Feature-Space Rate--Task Objective}

For each decoded P-frame, task distortion is measured in the detector
feature space as
\begin{equation}
    D_t^{\mathrm{task}}
    =
    \frac{1}{N_F}
    \left\|
        \hat{F}_t-F_t
    \right\|_2^2,
    \label{eq:taskdist}
\end{equation}
where $N_F$ is the number of elements in the matched feature tensor,
encouraging the adapted codec to preserve detector-relevant
information rather than penalize RGB reconstruction error uniformly.

Let $R_t$ denote the differentiable rate estimate, expressed in BPP,
obtained from the entropy model of DMC. The frame-level rate--task
objective is
\begin{equation}
    \mathcal{L}_t
    =
    R_t
    +
    \lambda(q)\,w_t D_t^{\mathrm{task}},
    \label{eq:frame_loss}
\end{equation}
and the loss over the six inter-coded frames is
\begin{equation}
    \mathcal{L}
    =
    \frac{1}{6}
    \sum_{t=1}^{6}
    \mathcal{L}_t .
    \label{eq:loss}
\end{equation}
The temporal weights used in our training configuration are
\begin{equation}
    \mathbf{w}
    =
    [0.5,\;1.2,\;0.5,\;0.9,\;0.5,\;1.2],
    \label{eq:temporal_weights}
\end{equation}
modulating each P-frame's contribution to the task-distortion term
while leaving the entropy-rate term unchanged. These weights partially
compensate for the hierarchical quality offsets in \eqref{eq:qeff}:
P-frames coded at the base quality index (coarser effective coding
quality) generally receive a larger weight than those coded at a
higher effective quality, so that their task-relevant information is
not under-supervised; the exact per-frame values were set empirically
rather than by a fixed per-category rule.

During back-propagation, gradients from $D_t^{task}$ propagate
through the cloned frontend and the decoded frame into DMC,
while the pretrained DMCI and teacher branch remain frozen;
the detector backend is not involved in fine-tuning. The rate $R_t$ in \eqref{eq:frame_loss} is an entropy-model
estimate used only for differentiable training; final evaluation
instead uses actual coded-stream bitrate, including intra-frame and
stream overhead.

%% file: chapters/figure/fig1_architecture.tex
\begin{figure*}[!t]
    \centering
    \includegraphics[width=\textwidth]{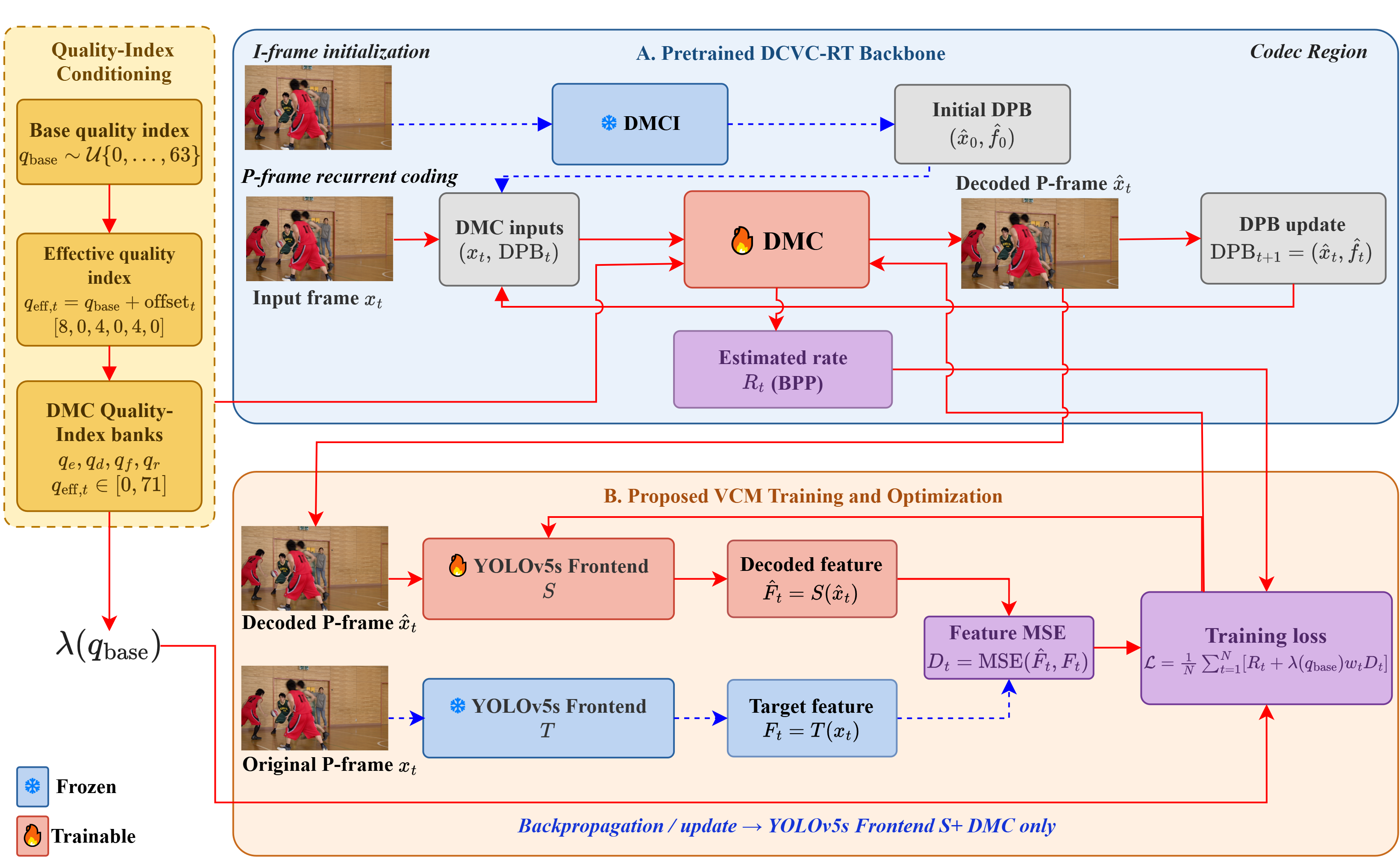}
    \caption{Overall architecture of our Task-Oriented Variable-Rate DCVC-RT framework; only the inter-frame DMC and cloned
    frontend are adapted under the proposed variable-rate rate--task objective. }
    \label{fig:architecture}
\end{figure*}

%% file: chapters/table/table_sequences.tex
\begin{table}[!t]

\caption{SFU-HW-Objects-v1 test sequences \cite{sfuobjects}.}
\label{tab:sequences}
\centering
\renewcommand{\arraystretch}{0.95}
\resizebox{\linewidth}{!}{%
\begin{tabular}{clrclr}
\toprule

\multicolumn{3}{c}{\textbf{Class D}} &
\multicolumn{3}{c}{\textbf{Class C}} \\
\cmidrule(lr){1-3}\cmidrule(lr){4-6}
Size & Sequence & \#Frames & Size & Sequence & \#Frames \\
\midrule
\multirow{4}{*}{416$\times$240}
 & BQSquare       & 600
 & \multirow{4}{*}{832$\times$480}
 & BQMall          & 600 \\

 & BasketballPass & 500
 & & BasketballDrill & 500 \\

 & BlowingBubbles & 500
 & & PartyScene      & 500 \\

 & RaceHorses     & 300
 & & RaceHorses      & 300 \\
\midrule
\multicolumn{4}{l}{\textit{Total frames}} & & \textbf{3,800} \\
\bottomrule
\end{tabular}%
}
\end{table}

%% file: chapters/table/table_matched_rate.tex
\begin{table*}[!t]
\caption{Overall comparison for mAP@0.5 and mAP@[0.5:0.95] over test sequences at four QPs.}
\label{tab:matched_rate}
\centering
\setlength{\tabcolsep}{3.5pt}
\resizebox{\linewidth}{!}{%
\begin{tabular}{lllcccccccc}
\toprule
\multirow{2}{*}{BPP}& \multirow{2}{*}{Class}&\multirow{2}{*}{Sequence} 
    & \multicolumn{2}{c}{HEVC} 
    & \multicolumn{2}{c}{SVC Base$^{*}$}
    & \multicolumn{2}{c}{DCVC-RT}
    & \multicolumn{2}{c}{\method{}} \\
\cmidrule(lr){4-5}\cmidrule(lr){6-7}\cmidrule(lr){8-9}\cmidrule(lr){10-11}
&&
    & {\scriptsize $\mapmetric$} & {\scriptsize $\mapfull$}
    & {\scriptsize $\mapmetric$} & {\scriptsize $\mapfull$}
    & {\scriptsize $\mapmetric$} & {\scriptsize $\mapfull$}
    & {\scriptsize $\mapmetric$} & {\scriptsize $\mapfull$} \\
\midrule
\multirow{9}{*}{0.08} & \multirow{4}{*}{C} & BQMall 
    & 51.4 & 29.3 
    & 52.6 & 30.1 
    & 53.1 & 30.3 
    & \textbf{53.2} & \textbf{30.4} \\
 &  & BasketballDrill 
    & 31.8 & 19.6 
    & 33.1 & 20.9 
    & \textbf{33.8} & \textbf{21.2} 
    & 33.3 & 21.0 \\
 &  & PartyScene 
    & 64.1 & 45.0 
    & 67.8 & 47.6 
    & 67.0 & 47.3 
    & \textbf{69.8} & \textbf{48.5} \\
 &  & RaceHorses 
    & 86.3 & 57.4 
    & 88.0 & 58.3 
    & 80.7 & 51.2 
    & \textbf{87.3} & \textbf{57.8} \\
\cmidrule(l){2-11}
 & \multirow{4}{*}{D} & BQSquare 
    & 49.8 & 29.5 
    & 55.3 & 33.3 
    & 53.5 & 32.6 
    & \textbf{58.4} & \textbf{36.5} \\
 &  & BasketballPass 
    & 32.9 & 19.0 
    & 36.6 & 22.3 
    & 41.2 & 24.9 
    & \textbf{41.4} & \textbf{25.3} \\
 &  & BlowingBubbles 
    & 36.6 & 27.1 
    & 76.0 & 53.4 
    & \textbf{86.4} & \textbf{61.7} 
    & 85.8 & 60.1 \\
 &  & RaceHorses 
    & 70.8 & 43.0 
    & 79.6 & 50.5 
    & 75.1 & 46.3 
    & \textbf{84.0} & \textbf{54.7} \\
\cmidrule(l){2-11}
 & & \textit{Average} 
    & 53.0 & 33.7 
    & 61.1 & 39.6 
    & 61.4 & 39.4 
    & \textbf{64.2} & \textbf{41.8} \\
\midrule
0.04 & \multicolumn{2}{c}{\textit{Average}} 
    & 47.2 & 29.0 
    & 37.9 & 22.2 
    & \textbf{58.1} & 36.6 
    & 57.7 & \textbf{37.0} \\
\midrule
0.06 & \multicolumn{2}{c}{\textit{Average}} 
    & 50.7 & 32.0 
    & 58.2 & 37.4 
    & 60.1 & 38.2 
    & \textbf{63.0} & \textbf{40.9} \\
\midrule
0.10 & \multicolumn{2}{c}{\textit{Average}} 
    & 55.1 & 35.3 
    & 62.4 & 40.6 
    & 62.2 & 40.2 
    & \textbf{64.8} & \textbf{42.2} \\
\midrule
0.13 & \multicolumn{2}{c}{\textit{Average}} 
    & 58.2 & 37.3 
    & 69.8 & 46.3 
    & 64.6 & 42.4 
    & \textbf{65.5} & \textbf{42.6} \\
\midrule
0.16 & \multicolumn{2}{c}{\textit{Average}} 
    & 60.4 & 38.8 
    & 70.5 & 46.8 
    & \textbf{70.5} & \textbf{46.5} 
    & 65.6 & 42.7 \\
\bottomrule
\end{tabular}%
}
\vspace{1pt}

\parbox{\linewidth}{\scriptsize\centering
$^{\ast}$SVC uses estimated BPP and a narrower measured range; shown for reference only.}
\end{table*}

%% file: chapters/4_Experimental_Setup_and_Results.tex
\section{Experiments} \label{sec:experiment}
\subsection{Implementation Details}
\label{sec:setup}

\textbf{Training Details:}
We fine-tune \method{} on the Vimeo-90K Septuplet dataset
\cite{vimeo90k}, which contains 91,701 seven-frame sequences
at $448\times256$ resolution. During training, random
$256\times256$ crops and horizontal flipping are applied for
data augmentation. The model is optimized using Adam with a
learning rate of $10^{-6}$, mixed-precision training, and a
global batch size of four for 30 epochs. A held-out subset of
Vimeo-90K is used for validation, while none of the test
sequences are used for training or checkpoint selection.

Evaluation is conducted on the SFU-HW-Objects-v1 Class-C
and Class-D sequences \cite{sfuobjects} listed in
Table~\ref{tab:sequences}, comprising eight sequences and
3,800 frames in total. For testing, all compared methods,
including \method{}, pretrained DCVC-RT, HEVC, and SVC Base,
are evaluated using the same pretrained YOLOv5s detector.
The cloned YOLOv5s frontend is used only during training and
is not involved in the shared-detector evaluation.

The evaluated operating points are
$q=\{0,12,24,36,48,63\}$ for \method{},
$q=\{0,10,27,32,42,53,63\}$ for pretrained DCVC-RT,
and QP $=\{47,42,37,32,27,22\}$ for HEVC.
\method{} and pretrained DCVC-RT use the same FP16 coding
implementation with a reset interval of 32 and a force-zero
threshold of 0.12. HEVC \cite{sullivan2012hevc} is encoded
using x265 in Low-Delay-P mode with one initial I-frame,
no B-frames, and scenecut disabled.

\textbf{Evaluation Methodologies:}
Following prior VCM studies \cite{svc}, detection performance
is evaluated using mAP@0.5 and mAP@[0.5:0.95], while bitrate
is reported in bits per pixel (BPP). BPP is
obtained from the actual coded bitstreams. SVC Base
\cite{svc} is reported using estimated BPP and is therefore
included only as an exploratory reference. Rate--accuracy performance
is summarized using BD-rate, with HEVC as the anchor. Specifically, BD-R$_{50}$ and BD-R$_{50:95}$ denote BD-rate under the mAP@0.5 and mAP@[0.5:0.95] axes,
respectively, with the corresponding accuracy gains reported as
BD-R$_{50}$ and BD-R$_{50:95}$. Lower BPP and negative BD-rate indicate better coding efficiency, whereas higher mAP indicates better detection performance. 

\input{chapters/figure/fig3_qualitative}
\input{chapters/figure/fig2_rd_curves}

\subsection{Experimental Results}
\label{sec:results}

\subsubsection{Overall Detection Performance}
\label{sec:matched-rate}

We first report absolute detection accuracy at fixed bitrates, then
summarize rate--task efficiency across the full operating range with
BD-rate. Table~\ref{tab:matched_rate} lists $\mapmetric$ and
$\mapfull$ interpolated at six common bitrates (0.04 to 0.16~bpp)
over the eight Class-C and Class-D sequences, with the 0.08~bpp
point reported per sequence and the other five rates summarized by
the eight-sequence average. All matched-rate values are obtained by
interpolation within the measured operating range, with no
extrapolation. Among the methods evaluated using actual bitstream
BPP, \method{} achieves the highest accuracy under both metrics at
four of the six rates (0.06--0.13~bpp). At 0.04~bpp, pretrained
DCVC-RT is slightly higher in $\mapmetric$ (58.1\% versus 57.7\%),
while at 0.16~bpp it performs better under both metrics
(70.5\%/46.5\% versus 65.6\%/42.7\%). The advantage of \method{}
over HEVC is strongest in the low-rate regime, peaking at
0.06~bpp with a +12.3~pp gain in $\mapmetric$, and generally
narrows toward the high-rate end.
In addition, Fig.~\ref{fig:qualitative} provides a qualitative example of BasketballPass. At the selected operating point, \method{} achieves
comparable detection results at 0.0665~bpp, compared with
0.0814~bpp for HEVC and 0.0924~bpp for pretrained DCVC-RT.
\input{chapters/table/table1_bd}
\subsubsection{BD-Rate Analysis}
\label{sec:bd-analysis}

Table~\ref{tab:bd} summarizes the HEVC-anchored BD-rate for all eight
sequences. The HEVC-anchored BD-rate averaged over all eight Class-C and
Class-D sequences is -62.7\%/-64.6\% for \method{}, compared with
-54.9\%/-58.1\% for pretrained DCVC-RT and -42.9\%/-44.6\% for SVC
Base. \method{} therefore achieves the most favorable average
HEVC-anchored rate position under both task metrics. The
largest difference is observed on RaceHorses, where pretrained
DCVC-RT falls below the HEVC anchor (+33.8\% / +17.0\%), while
\method{} remains favorable (-24.8\% / -23.6\%). Overall, the Class-C
results further demonstrate the sequence-dependent behavior of the
task-oriented adaptation.

 Fig.~\ref{fig:rd_all} presents the underlying
sequence-level actual-BPP--$\mapmetric$ characteristics for the four
sequences (Class~D and Class~C) showing the largest differences
between \method{} and pretrained DCVC-RT, illustrating
content-dependent rate--task behavior. The per-sequence results remain content-dependent: on Class~D,
\method{} performs better on BQSquare and RaceHorses, whereas
pretrained DCVC-RT is more favorable on BasketballPass and
BlowingBubbles. The larger improvement on RaceHorses contributes
substantially to the overall average. On the four SFU-HW-Objects-v1 Class-C sequences, evaluated using the
same checkpoint and protocol without further fine-tuning, the
per-sequence behavior remains similarly content dependent: pretrained
DCVC-RT yields more favorable results on BQMall and BasketballDrill,
whereas \method{} performs better on PartyScene and RaceHorses.

\subsubsection{Model Complexity}
\label{sec:operating-range}

\input{chapters/table/table_runtime}

Task-oriented fine-tuning also recalibrates the correspondence between
the DCVC-RT quality index and the realized bitrate: the adapted model
does not reproduce the pretrained codec's ultra-low-rate endpoint,
though it retains variable-rate operation. This motivates the use of
actual bitstream BPP, rather than matched quality indices, for
cross-model comparisons, and limits the BD interpretation to the
measured overlap region. Table~\ref{tab:runtime} summarizes the resulting codec-only
throughput alongside BD-rate: \method{} improves BD-rate over
pretrained DCVC-RT at effectively the same runtime, the
$-1.98\%$/$-0.72\%$ FPS difference falling within run-to-run
measurement noise, as expected since the adaptation only fine-tunes
existing weights and adds no module to the codec inference path.

%% file: chapters/figure/fig3_qualitative.tex
\begin{figure*}[!t]
  \centering
  \includegraphics[width=0.24\textwidth]{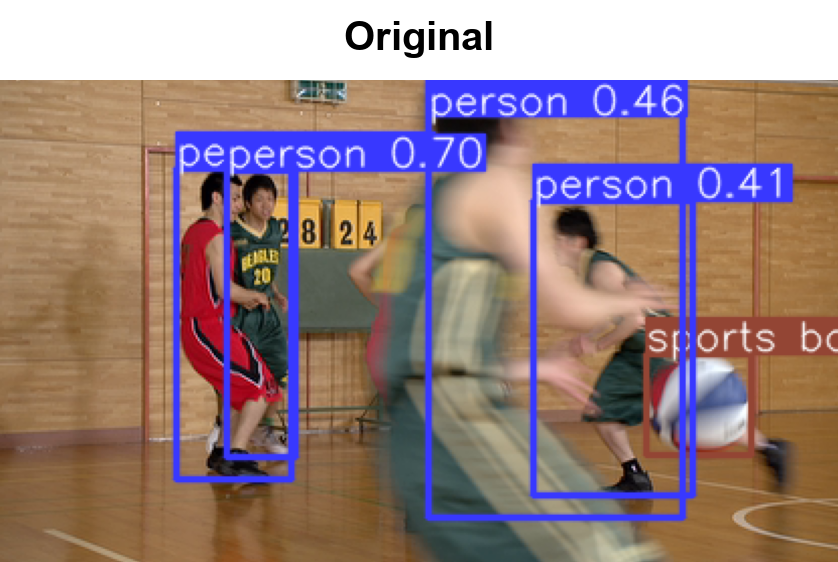}\hfill
  \includegraphics[width=0.24\textwidth]{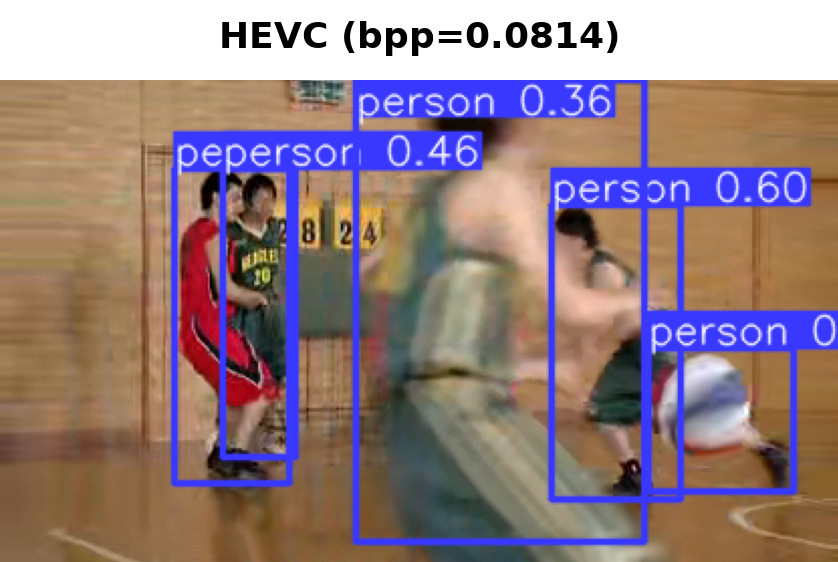}\hfill
  \includegraphics[width=0.24\textwidth]{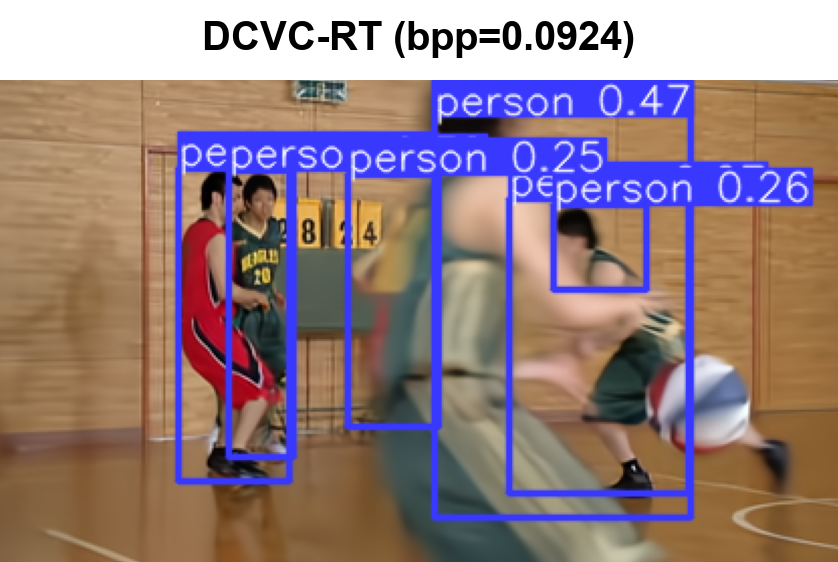}\hfill
  \includegraphics[width=0.24\textwidth]{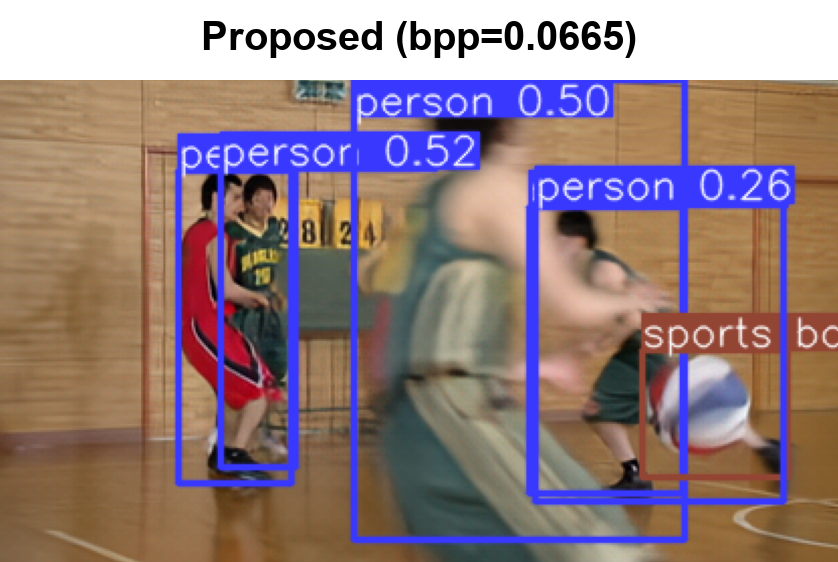}
  \caption{Qualitative object-detection comparisons on a representative BasketballPass frame.}
  \label{fig:qualitative}
\end{figure*}

%% file: chapters/figure/fig2_rd_curves.tex
\begin{figure*}[t]
    \centering
    \includegraphics[width=0.24\textwidth]{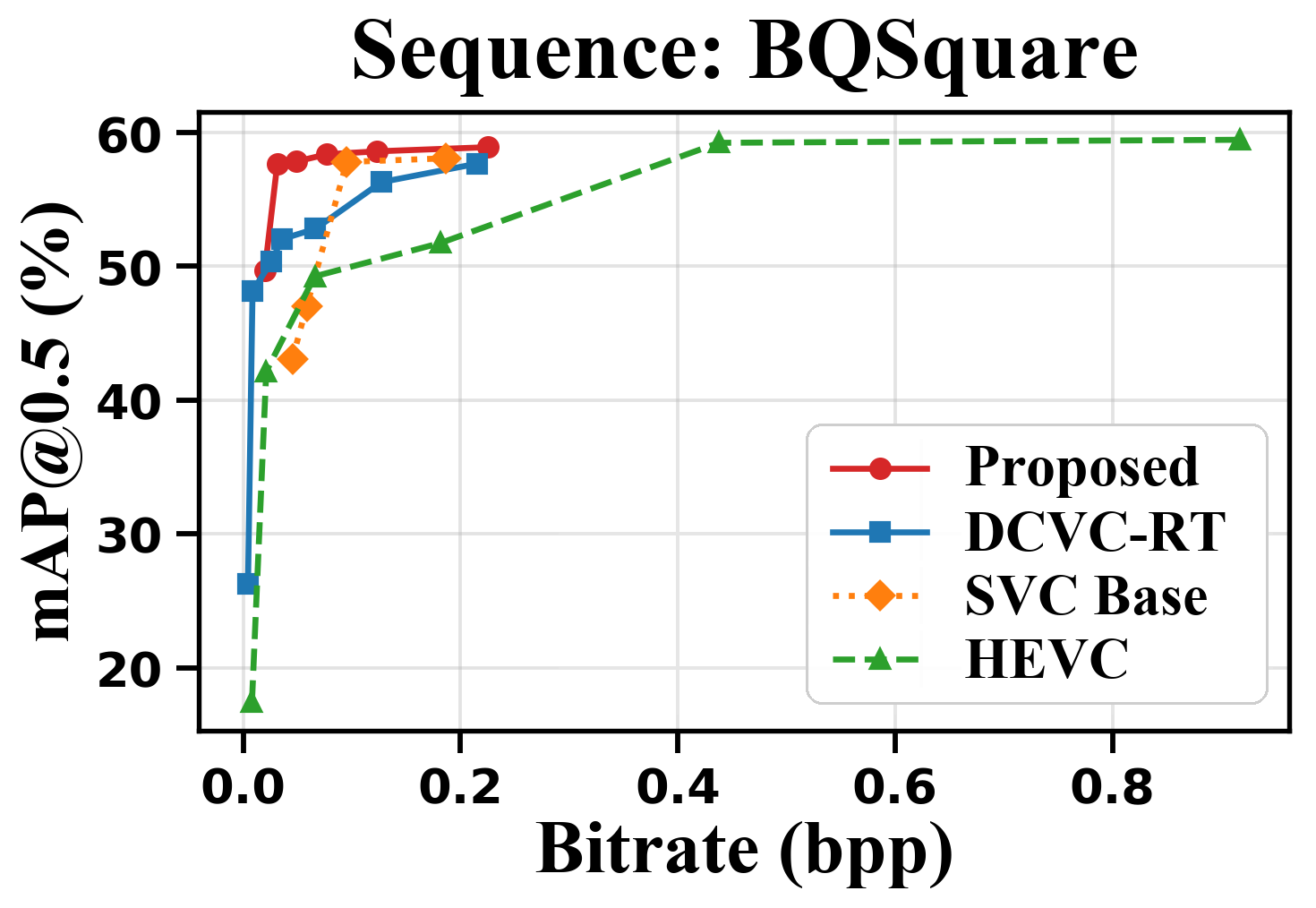}\hfill
    \includegraphics[width=0.24\textwidth]{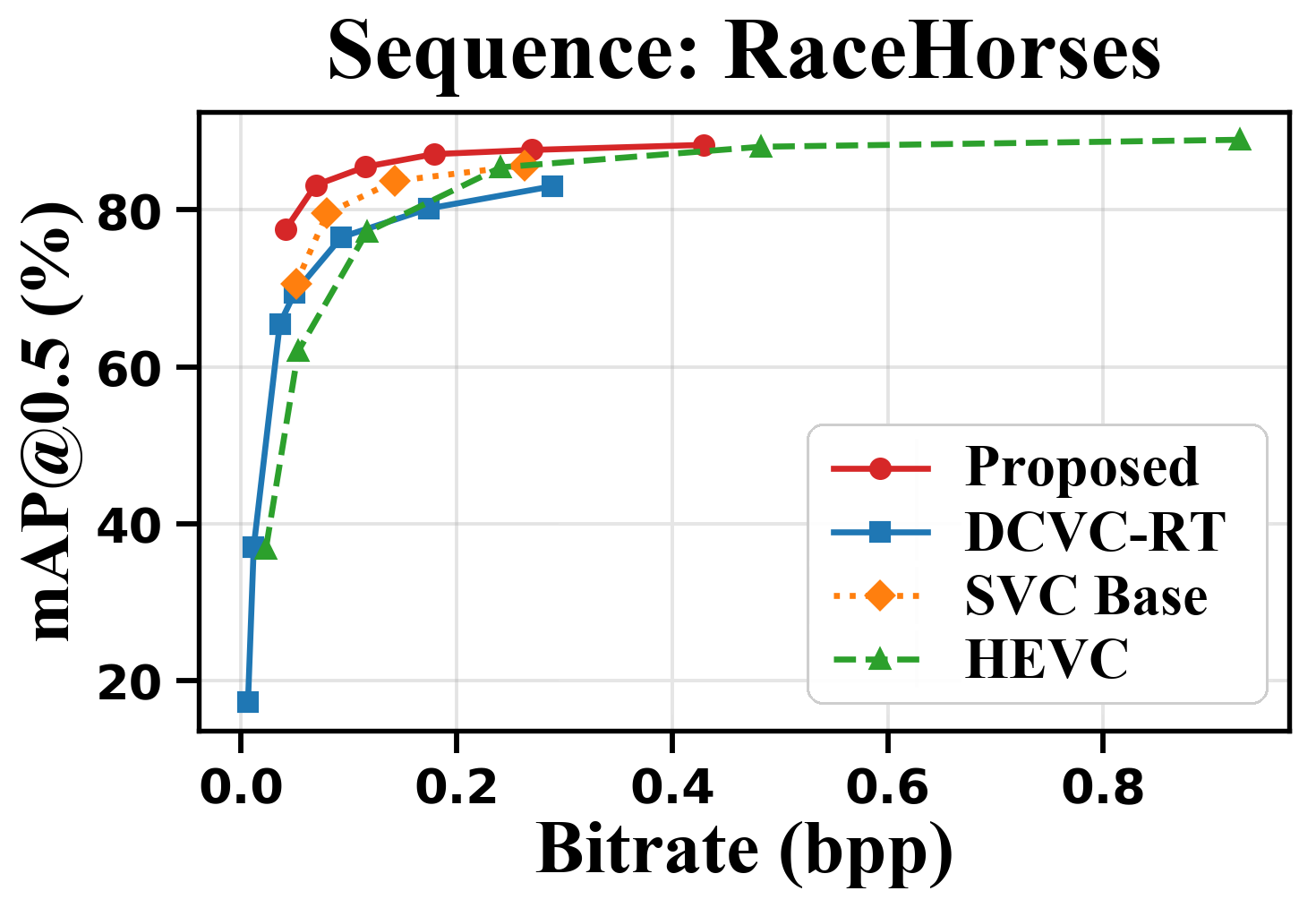}\hfill
    \includegraphics[width=0.24\textwidth]{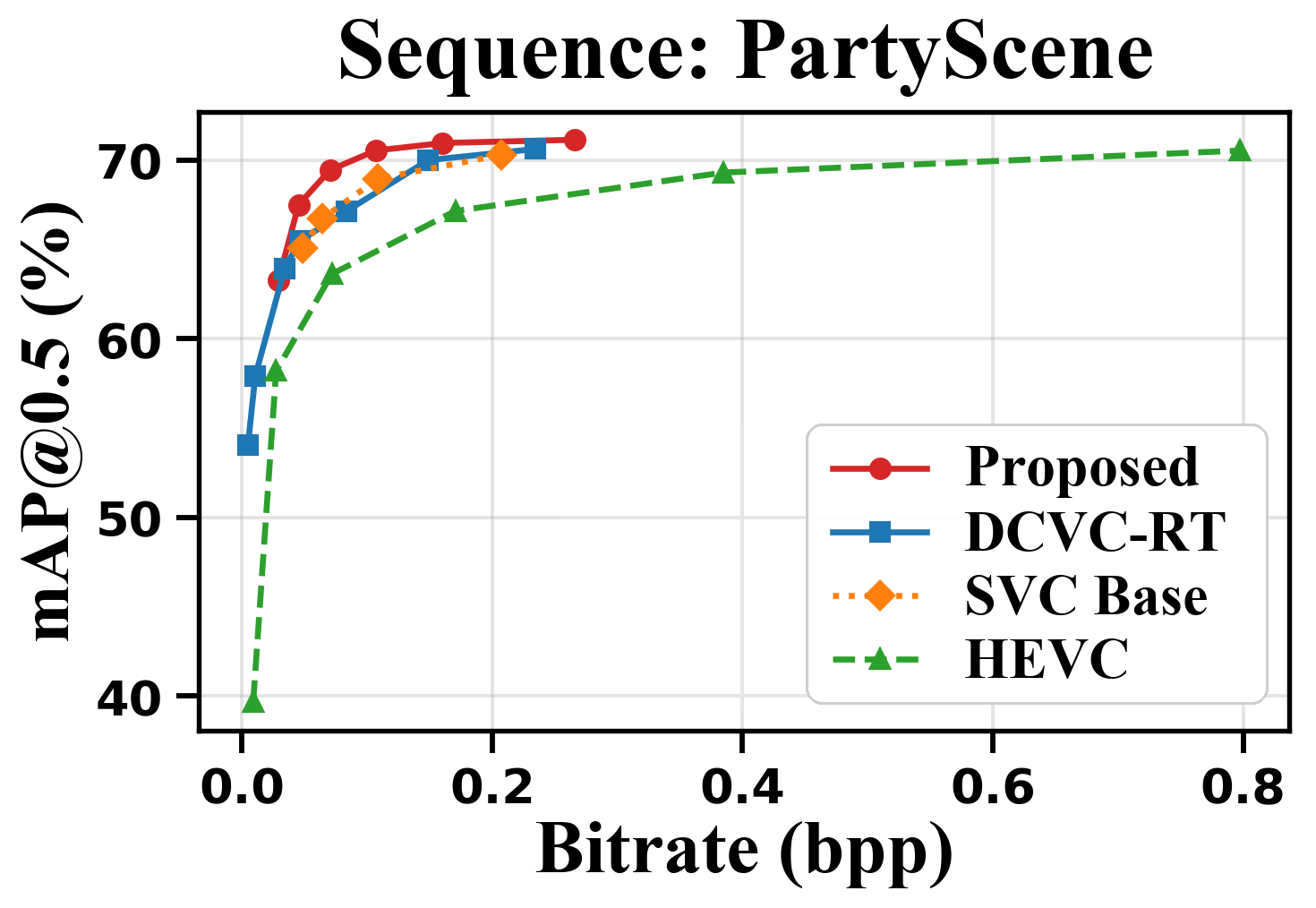}\hfill
    \includegraphics[width=0.24\textwidth]{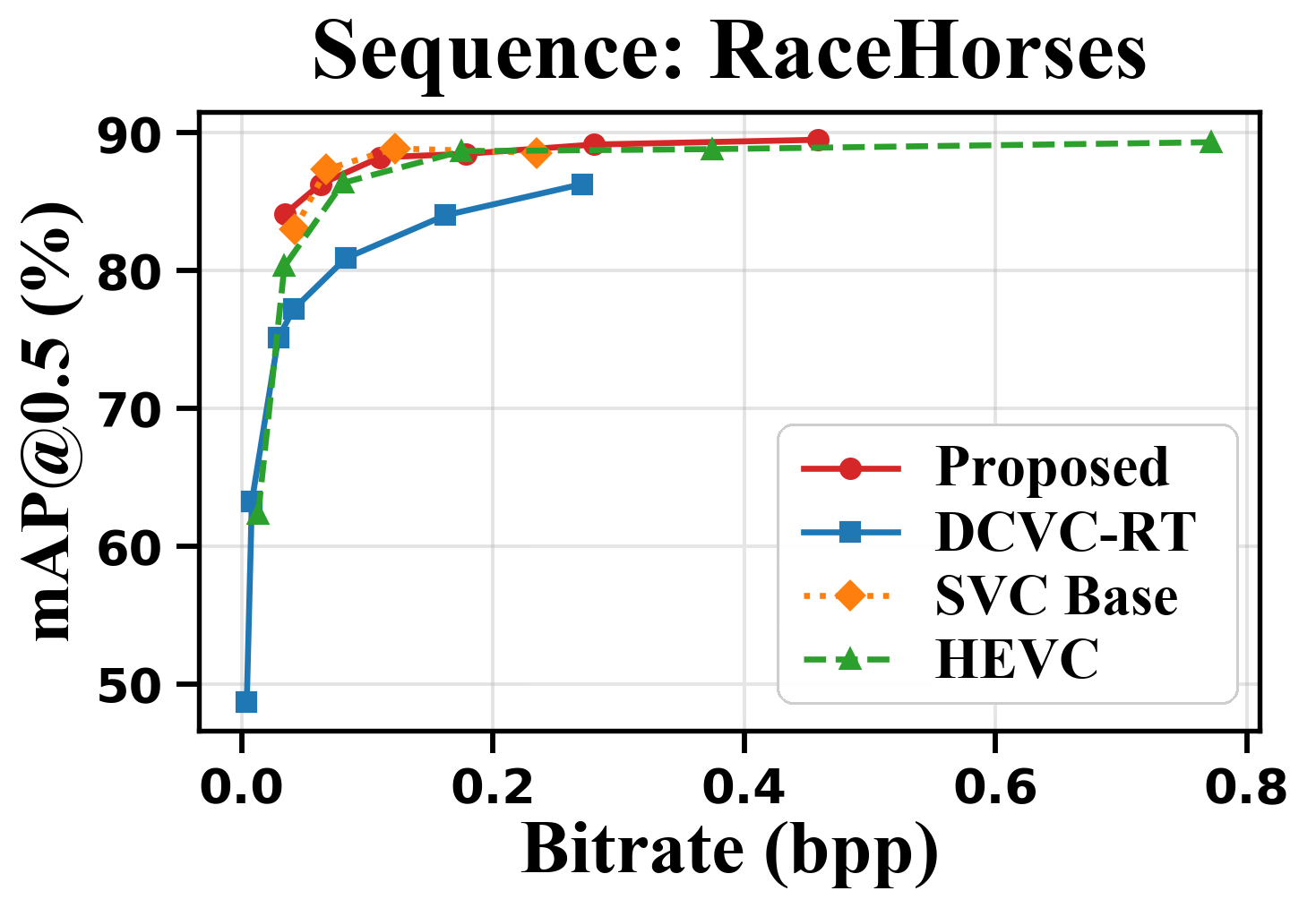}

    \caption{Rate--Accuracy performance comparisons on BQSquare, RaceHorses (Class D), PartyScene, and RaceHorses (Class C), respectively.}
    \label{fig:rd_all}
\end{figure*}

%% file: chapters/table/table1_bd.tex
\begin{table}[!t]
\caption{BD-Rate comparison with HEVC as the anchor.}
\label{tab:bd}
\centering
\resizebox{\linewidth}{!}{%
\begin{tabular}{llrrrrrr}
\toprule
& & \multicolumn{2}{c}{SVC Base} &
    \multicolumn{2}{c}{DCVC-RT} &
    \multicolumn{2}{c}{\method{}} \\
\cmidrule(lr){3-4}\cmidrule(lr){5-6}\cmidrule(lr){7-8}
{\scriptsize Class} & {\scriptsize Sequence} &
{\scriptsize BD-R$_{50}$} & {\scriptsize BD-R$_{95}$} &
{\scriptsize BD-R$_{50}$} & {\scriptsize BD-R$_{95}$} &
{\scriptsize BD-R$_{50}$} & {\scriptsize BD-R$_{95}$} \\
\midrule
\multirow{4}{*}{C}
 & BQMall          & -58.0 & -60.4 & \textbf{-75.0} & \textbf{-77.8} & -66.6 & -75.1 \\
 & BasketballDrill & -44.7 & -49.1 & \textbf{-77.4} & \textbf{-73.9} & -47.7 & -58.4 \\
 & PartyScene      & -61.7 & -67.9 & -60.4 & -71.1 & \textbf{-74.8} & \textbf{-72.3} \\
 & RaceHorses      & -26.1 & -23.0 & +33.8 & +17.0 & \textbf{-24.8} & \textbf{-23.6} \\
\midrule
\multirow{4}{*}{D}
 & BQSquare        & -33.0 & -25.6 & -67.9 & -69.0 & \textbf{-87.7} & \textbf{-87.3} \\
 & BasketballPass  & -24.3 & -29.3 & \textbf{-69.9} & \textbf{-70.0} & -62.8 & -61.8 \\
 & BlowingBubbles  & -58.2 & -65.5 & \textbf{-86.6} & \textbf{-87.6} & -78.0 & -80.2 \\
 & RaceHorses      & -36.8 & -36.1 & -36.1 & -32.2 & \textbf{-59.2} & \textbf{-58.5} \\
\midrule
\multicolumn{2}{l}{\textit{Average (8 sequences)}}
 & -42.9 & -44.6
 & -54.9 & -58.1
 & \textbf{-62.7} & \textbf{-64.6} \\
\bottomrule
\end{tabular}%
}
\vspace{1pt}

\end{table}

%% file: chapters/table/table_runtime.tex
\begin{table}[!t]
\caption{Complexity and BD-R$_{50}$ analysis.}
\label{tab:runtime}
\centering
\begin{tabular}{lcc}
\toprule
Method & Enc/Dec (FPS) & BD-R$_{50}$ (\%) \\
\midrule
DCVC-RT          & 56.49 / 66.59 & -54.9 \\
DCVC-RT-VCM (ours) & 55.37 / 66.11 & \textbf{-62.7} \\
\bottomrule
\end{tabular}
\vspace{2pt}

\parbox{\linewidth}{\scriptsize\centering
FPS (Frames Per Second is measured on average for the class D size.}
\end{table}

%% file: chapters/5_Conclusion.tex
\section{Conclusion}

This work investigated whether a practical real-time variable-rate
neural video codec can be specialized for machine analysis without
redesigning its coding architecture. By incorporating detector-feature
supervision into the P-frame adaptation of DCVC-RT, the proposed method
redirects the optimization objective toward object-detection utility
while retaining the pretrained intra-frame path and native variable-rate
mechanism. Averaged over all eight Class-C and Class-D sequences, the
adapted codec achieves HEVC-anchored BD-rates of -62.7\%/-64.6\%,
compared with -54.9\%/-58.1\% for pretrained DCVC-RT. The gains remain
content dependent: \method{} is more favorable on BQSquare, RaceHorses
(Class~D and Class~C), and PartyScene, whereas pretrained DCVC-RT remains
more favorable on BasketballPass, BlowingBubbles, BQMall, and
BasketballDrill. Task-oriented fine-tuning does not materially affect
codec-side throughput, but it recalibrates the quality-to-bitrate mapping,
particularly at the low-rate end. Content dependence and operating-range
calibration therefore remain important practical considerations. Since
both feature supervision and task evaluation use YOLOv5s, generalization
to unseen detector architectures remains an important direction for future
work.
\section*{Acknowledgment}
This work has been supported/partly supported by VNU University of Engineering and Technology under project number CN25.18.

%% file: references.bib
@article{vcm,
  author  = {Duan, Ling-Yu and Liu, Jiaying and Yang, Wenhan and Huang, Tiejun and Gao, Wen},
  title   = {Video Coding for Machines: A Paradigm of Collaborative Compression and Intelligent Analytics},
  journal = {IEEE Trans. Image Process.},
  volume  = {29},
  pages   = {8680--8695},
  year    = {2020},
  doi     = {10.1109/TIP.2020.3016485}
}

@article{yang2024vcm,
  author  = {Yang, Wenhan and Huang, Haofeng and Hu, Yueyu and Duan, Ling-Yu and Liu, Jiaying},
  title   = {Video Coding for Machines: Compact Visual Representation Compression for Intelligent Collaborative Analytics},
  journal = {IEEE Trans. Pattern Anal. Mach. Intell.},
  volume  = {46},
  number  = {7},
  pages   = {5174--5191},
  year    = {2024},
  doi     = {10.1109/TPAMI.2024.3367293}
}

@article{tian2024lowbitrate,
  author  = {Tian, Yuan and Lu, Guo and Yan, Yichao and Zhai, Guangtao and Chen, Li and Gao, Zhiyong},
  title   = {A Coding Framework and Benchmark Towards Low-Bitrate Video Understanding},
  journal = {IEEE Trans. Pattern Anal. Mach. Intell.},
  volume  = {46},
  number  = {8},
  pages   = {5852--5872},
  year    = {2024},
  doi     = {10.1109/TPAMI.2024.3367879}
}

@inproceedings{tian2023smc,
  author    = {Tian, Yuan and Lu, Guo and Zhai, Guangtao and Gao, Zhiyong},
  title     = {Non-Semantics Suppressed Mask Learning for Unsupervised Video Semantic Compression},
  booktitle = {Proc. IEEE/CVF Int. Conf. Comput. Vis. (ICCV)},
  pages     = {13610--13622},
  year      = {2023}
}

@inproceedings{dvc,
  author    = {Lu, Guo and Ouyang, Wanli and Xu, Dong and Zhang, Xiaoyun and Cai, Chunlei and Gao, Zhiyong},
  title     = {{DVC}: An End-to-End Deep Video Compression Framework},
  booktitle = {Proc. IEEE/CVF Conf. Comput. Vis. Pattern Recognit. (CVPR)},
  pages     = {11006--11015},
  year      = {2019},
  doi       = {10.1109/CVPR.2019.01126}
}

@inproceedings{ssf,
  author    = {Agustsson, Eirikur and Minnen, David and Johnston, Nick and Ball{\'e}, Johannes and Hwang, Sung Jin and Toderici, George},
  title     = {Scale-Space Flow for End-to-End Optimized Video Compression},
  booktitle = {Proc. IEEE/CVF Conf. Comput. Vis. Pattern Recognit. (CVPR)},
  pages     = {8503--8512},
  year      = {2020}
}

@inproceedings{canfvc,
  author    = {Ho, Yung-Han and Chang, Chih-Peng and Chen, Peng-Yu and Gnutti, Alessandro and Peng, Wen-Hsiao},
  title     = {{CANF-VC}: Conditional Augmented Normalizing Flows for Video Compression},
  booktitle = {Proc. Eur. Conf. Comput. Vis. (ECCV)},
  pages     = {207--223},
  year      = {2022}
}

@inproceedings{dcvc,
  author    = {Li, Jiahao and Li, Bin and Lu, Yan},
  title     = {Deep Contextual Video Compression},
  booktitle = {Adv. Neural Inf. Process. Syst. (NeurIPS)},
  volume    = {34},
  pages     = {18114--18125},
  year      = {2021}
}

@article{dcvctcm,
  author  = {Sheng, Xihua and Li, Jiahao and Li, Bin and Li, Li and Liu, Dong and Lu, Yan},
  title   = {Temporal Context Mining for Learned Video Compression},
  journal = {IEEE Trans. Multimedia},
  volume  = {25},
  pages   = {7311--7322},
  year    = {2023},
  doi     = {10.1109/TMM.2022.3220421}
}

@inproceedings{dcvcrt,
  author    = {Jia, Zhaoyang and Li, Bin and Li, Jiahao and Xie, Wenxuan and Qi, Linfeng and Li, Houqiang and Lu, Yan},
  title     = {Towards Practical Real-Time Neural Video Compression},
  booktitle = {Proc. IEEE/CVF Conf. Comput. Vis. Pattern Recognit. (CVPR)},
  pages     = {12543--12552},
  year      = {2025},
  doi       = {10.1109/CVPR52734.2025.01170}
}

@article{kim2024msfc,
  author  = {Kim, Yeongwoong and Jeong, Hyewon and Yu, Janghyun and Kim, Younhee and Lee, Jooyoung and Jeong, Se Yoon and Kim, Hui Yong},
  title   = {End-to-End Learnable Multi-Scale Feature Compression for {VCM}},
  journal = {IEEE Trans. Circuits Syst. Video Technol.},
  volume  = {34},
  number  = {5},
  pages   = {3156--3167},
  year    = {2024},
  doi     = {10.1109/TCSVT.2023.3302858}
}

@article{transvfc,
  author  = {Sun, Yuxiao and Zhao, Yao and Liu, Meiqin and Yao, Chao and Bai, Huihui and Lin, Chunyu and Lin, Weisi},
  title   = {{TransVFC}: A Transformable Video Feature Compression Framework for Machines},
  journal = {Pattern Recognit.},
  volume  = {171},
  pages   = {112091},
  year    = {2026},
  doi     = {10.1016/j.patcog.2025.112091}
}

@article{choi2022image,
  author  = {Choi, Hyomin and Baji{\'c}, Ivan V.},
  title   = {Scalable Image Coding for Humans and Machines},
  journal = {IEEE Trans. Image Process.},
  volume  = {31},
  pages   = {2739--2754},
  year    = {2022},
  doi     = {10.1109/TIP.2022.3160602}
}

@inproceedings{choi2022svc,
  author    = {Choi, Hyomin and Baji{\'c}, Ivan V.},
  title     = {Scalable Video Coding for Humans and Machines},
  booktitle = {Proc. IEEE 24th Int. Workshop Multimedia Signal Process. (MMSP)},
  pages     = {1--6},
  year      = {2022},
  doi       = {10.1109/MMSP55362.2022.9949576}
}

@article{hmfvc,
  author  = {Huang, Zhimeng and Jia, Chuanmin and Wang, Shanshe and Ma, Siwei},
  title   = {{HMFVC}: A Human-Machine Friendly Video Compression Scheme},
  journal = {IEEE Trans. Circuits Syst. Video Technol.},
  volume  = {35},
  number  = {4},
  pages   = {3757--3769},
  year    = {2025},
  doi     = {10.1109/TCSVT.2022.3207596}
}

@inproceedings{deepsvc,
  author    = {Lin, Hongbin and Chen, Bolin and Zhang, Zhichen and Lin, Jielian and Wang, Xu and Zhao, Tiesong},
  title     = {{DeepSVC}: Deep Scalable Video Coding for Both Machine and Human Vision},
  booktitle = {Proc. 31st ACM Int. Conf. Multimedia},
  pages     = {9205--9214},
  year      = {2023},
  doi       = {10.1145/3581783.3612048}
}

@article{svc,
  author  = {Hadizadeh, Hadi and Baji{\'c}, Ivan V.},
  title   = {Learned Scalable Video Coding for Humans and Machines},
  journal = {EURASIP J. Image Video Process.},
  volume  = {2024},
  number  = {1},
  pages   = {41},
  year    = {2024},
  doi     = {10.1186/s13640-024-00657-w}
}

@inproceedings{ge2024taskaware,
  author    = {Ge, Xingtong and Luo, Jixiang and Zhang, Xinjie and Xu, Tongda and Lu, Guo and He, Dailan and Geng, Jing and Wang, Yan and Zhang, Jun and Qin, Hongwei},
  title     = {Task-Aware Encoder Control for Deep Video Compression},
  booktitle = {Proc. IEEE/CVF Conf. Comput. Vis. Pattern Recognit. (CVPR)},
  pages     = {26036--26045},
  year      = {2024}
}

@misc{yolov5,
  author       = {{Ultralytics}},
  title        = {{YOLOv5}},
  year         = {2020},
  howpublished = {GitHub repository},
  doi          = {10.5281/zenodo.3908559},
  url          = {https://github.com/ultralytics/yolov5}
}

@article{vimeo90k,
  author  = {Xue, Tianfan and Chen, Baian and Wu, Jiajun and Wei, Donglai and Freeman, William T.},
  title   = {Video Enhancement with Task-Oriented Flow},
  journal = {Int. J. Comput. Vis.},
  volume  = {127},
  number  = {8},
  pages   = {1106--1125},
  year    = {2019},
  doi     = {10.1007/s11263-018-01144-2}
}

@article{sfuobjects,
  author  = {Choi, Hyomin and Hosseini, Elahe and Alvar, Saeed Ranjbar and Cohen, Robert A. and Baji{\'c}, Ivan V.},
  title   = {A Dataset of Labelled Objects on Raw Video Sequences},
  journal = {Data Brief},
  volume  = {34},
  pages   = {106701},
  year    = {2021},
  doi     = {10.1016/j.dib.2020.106701}
}

@article{sullivan2012hevc,
  author  = {Sullivan, Gary J. and Ohm, Jens-Rainer and Han, Woo-Jin and Wiegand, Thomas},
  title   = {Overview of the High Efficiency Video Coding ({HEVC}) Standard},
  journal = {IEEE Trans. Circuits Syst. Video Technol.},
  volume  = {22},
  number  = {12},
  pages   = {1649--1668},
  year    = {2012},
  doi     = {10.1109/TCSVT.2012.2221191}
}
